%% file: main.tex
\documentclass[letterpaper]{article} 
\usepackage[preprint]{aaai2027}  
\usepackage[hyphens]{url}  
\usepackage{amsmath,amssymb,mathtools}
\usepackage{graphicx} 
\usepackage{natbib}  
\usepackage{caption} 
\usepackage{algorithm}
\usepackage{algorithmic}
\usepackage{booktabs}
\title{RIVET: Router-Informed, Verifier-Guided Expert Tailoring for MoE Self-Speculative Decoding }

\author{
    Yunhao Wang\textsuperscript{\rm 1, 2},
    Hongyu Zhao\textsuperscript{\rm 2},
    Zhenjia Mo\textsuperscript{\rm 2},
    Zihao Qiu\textsuperscript{\rm 2},
    Yong Zhao\textsuperscript{\rm 1}\corresponding
}

\affiliations{
    \textsuperscript{\rm 1}University of Electronic Science and Technology of China\\
    \textsuperscript{\rm 2}South China University of Technology
}

\begin{document}

\maketitle

\begin{abstract}
Self-speculative decoding accelerates large language model inference with a low-cost drafter derived from the target model, avoiding separate training, storage, and deployment. Existing methods mainly target dense models and skip whole layers or modules, underusing the expert-level sparsity of mixture-of-experts models. Moreover, their speedup potential often diminishes as batch size grows. The key challenge is therefore to construct training-free sparse draft paths for MoE LLMs that adapt to both input context and speculative-round dynamics. We present RIVET, a training-free and lossless self-speculative decoding framework for MoE LLMs. RIVET constructs sparse draft paths through a three-level decision hierarchy: historical verifier feedback identifies low-impact FFN layers for later-round skipping, router statistics assign per-layer expert budgets, and router scores select the active experts. The full target model verifies these drafts with the standard speculative acceptance rule, preserving its output distribution. We evaluate RIVET across diverse generation tasks using end-to-end wall-clock measurements. RIVET achieves up to $1.55\times$ speedup over vanilla MoE autoregressive decoding and retains a larger fraction of its batch-one speedup as batch size increases.
\end{abstract}


\section{Introduction}
\label{sec:introduction}

Large language models (LLMs) have advanced substantially in language understanding and generation, complex reasoning, and multimodal interaction. To reduce inference cost, frontier models such as gpt-oss and DeepSeek-V4 increasingly adopt mixture-of-experts (MoE) architectures~\citep{openai2025gptoss,deepseekai2026deepseekv4}. An MoE router activates only a small expert subset for each token~\citep{fedus2022switch}. This conditional computation decouples total capacity from active computation and lowers forward-pass cost. Nevertheless, dense and MoE LLMs still generate autoregressively, producing one new token per sequence at each decoding step. These serial forward passes constrain inference throughput and increase generation latency.

To alleviate this bottleneck, speculative decoding uses a lightweight draft model (drafter) to generate multiple candidate tokens. The target model verifies them in parallel within one forward pass~\citep{leviathan2023fast,chen2023accelerating}. When several candidates are accepted, one target-model call advances multiple decoding steps. Standard acceptance and correction rules preserve the target model's output distribution. Conventional systems typically deploy an independent auxiliary drafter. Some also require training, distillation, or model matching and add memory, storage, and coordination costs. Self-speculative decoding instead reuses the target model's parameters, representations, and partial computation for both drafting and verification~\citep{zhang2024draftverify,cha2026knapspec}. This design reduces drafting overhead without changing the original output distribution.

\begin{figure}[t]
    \centering
    \includegraphics[width=\columnwidth]{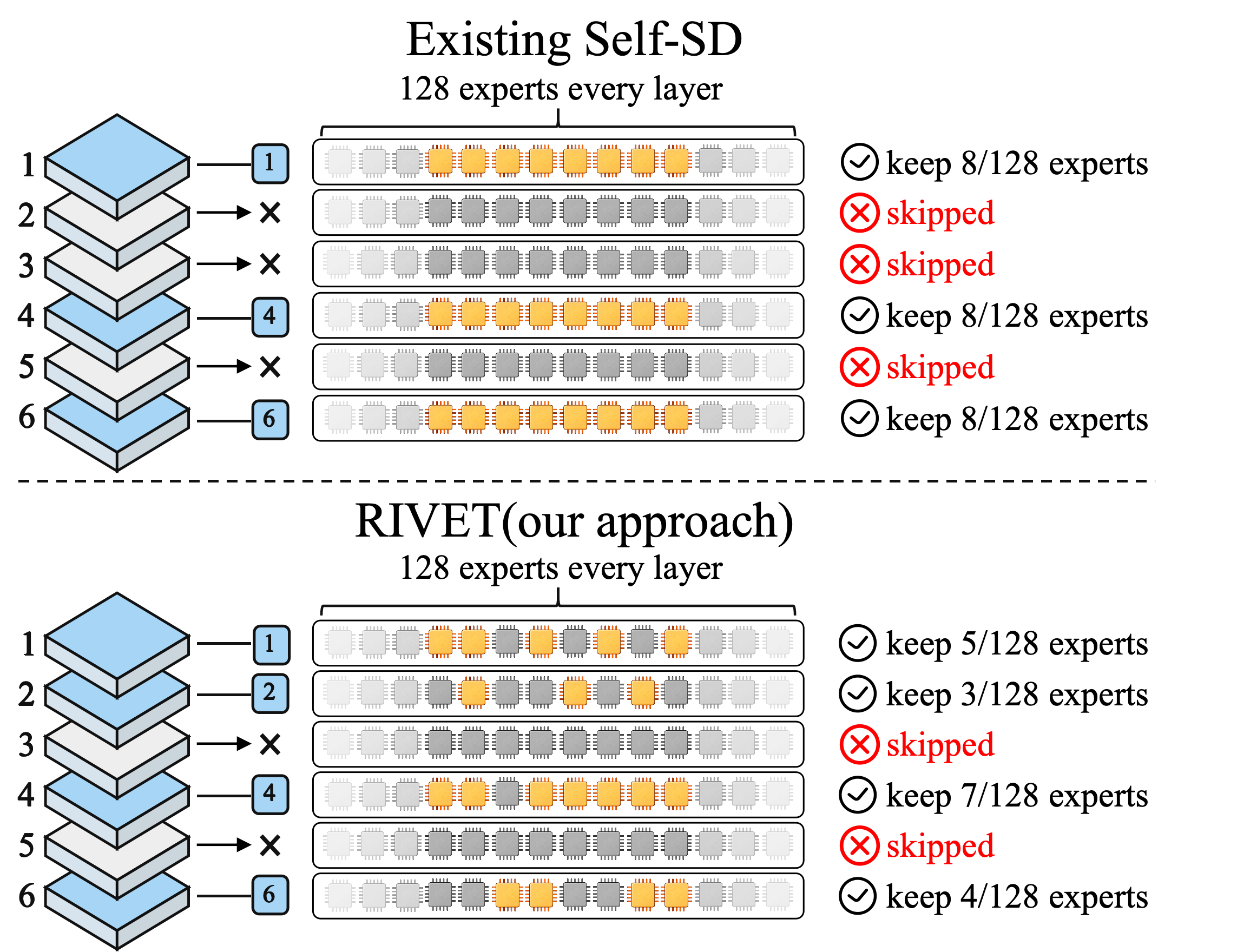}
    \caption{Existing Self-SD vs.\ RIVET. Existing methods typically skip entire FFN layers, whereas RIVET further adapts the expert budget and active experts within each retained layer.}
    \label{fig:rivet-motivation}
\end{figure}

However, directly transferring existing self-speculative decoding strategies to MoE models does not preserve effective speedups. These methods usually construct draft paths through early exits or layer- and module-level skipping~\citep{elhoushi2024layerskip,zhang2024draftverify,cha2026knapspec}. Skipping an entire feed-forward network (FFN) changes the hidden states passed to subsequent layers. Because an MoE router selects experts from these representations~\citep{fedus2022switch}, even a local shift can change the discrete Top-$k$ expert set. The widening prediction gap between the drafter and target model reduces candidate acceptance. Existing methods also treat each FFN as indivisible and overlook sparsity in expert counts and identities. MoE self-speculative decoding therefore requires draft paths designed for conditional expert computation rather than dense layer skipping. 

Beyond the challenge of constructing MoE draft paths, batch size introduces an additional systems-level consideration. In dense models, speculative speedup commonly declines with batch size as larger batches improve GPU utilization and reduce the relative benefit of speculative verification~\citep{su2023synergy}. In contrast, autoregressive MoE decoding can already cover many experts, while verifying additional candidates introduces limited new expert accesses~\citep{huang2025moesd}. Our profiling further shows that routed FFNs account for a substantial share of draft-generation latency, and that this share increases with
batch size. This trend makes routed-FFN computation an increasingly important target for end-to-end acceleration.

To address these challenges, we propose RIVET, a training-free and lossless self-speculative decoding framework for MoE LLMs. RIVET constructs expert-level sparse draft paths online through three dynamic decisions. First, historical verifier feedback estimates each FFN layer's influence on draft predictions, allowing low-impact FFNs to be skipped in later rounds. Second, router statistics allocate an expert budget to each executed layer. Simpler routing states use fewer experts, whereas uncertain states retain more. Third, the original router scores select the participating experts. RIVET also adapts speculation length from recent candidate acceptance, matching draft computation to input difficulty and the current speculation state. All decisions reuse router and verifier information already produced during inference and require neither an additional predictor nor extra training.

We evaluate RIVET end to end across multiple MoE language models, diverse generation tasks, and a range of batch sizes using wall-clock measurements. Under the standard speculative acceptance rule, RIVET preserves the target-model output distribution while achieving up to $1.55\times$ end-to-end speedup over vanilla MoE autoregressive decoding. As the batch size increases, RIVET retains substantial relative speedups in the moderate-batch regime and exhibits a more favorable scaling trend than existing self-speculative decoding methods.
The main contributions of this work are summarized as follows:
\begin{itemize}
    \item We systematically analyze why self-speculative decoding methods designed for dense Transformers cannot be directly transferred to MoE models while retaining their acceleration benefits. From the perspectives of expert verification efficiency and the FFN latency share, we further characterize the distinct optimization opportunities for MoE self-speculative decoding at moderate batch sizes.
    
    \item We introduce RIVET, a training-free self-speculative decoding framework for MoE language models. RIVET jointly leverages historical verifier feedback and current router information to determine which FFN layers to execute and which experts to activate. It further adapts the speculative length based on recent acceptance behavior, thereby constructing expert-level sparse draft paths online.

    \item We conduct end-to-end wall-clock evaluations across multiple MoE models and generation tasks. RIVET achieves up to $1.55\times$ speedup while preserving the target-model output distribution and exhibits favorable scaling behavior at moderate batch sizes. Ablation studies and latency breakdowns further validate the contributions of the dynamic signals and individual system components.
\end{itemize}

\section{Related Work}
\label{sec:related_work}

\subsection{Self-Speculative Decoding}

Self-speculative decoding reuses the parameters and partial computation paths of the target model to construct a drafter, thereby avoiding the additional training, storage, and deployment costs of an independent draft model.
LayerSkip applies early-exit loss during training, enabling intermediate layers to generate candidate tokens \citep{elhoushi2024layerskip}. In contrast, Draft \& Verify requires no additional training and constructs a lightweight draft path by skipping selected Transformer layers \citep{zhang2024draftverify}. KnapSpec further decouples Attention and MLP modules and formulates draft-path selection as a knapsack problem that maximizes tokens-per-time under context-length-dependent and hardware-specific latency \citep{cha2026knapspec}. Together, these methods advance self-speculative decoding from fixed layer skipping toward input-dependent control at the layer or module level. However, they primarily study dense Transformers, where the controlled units are usually complete layers, Attention modules, or MLP modules. In MoE models, routed FFNs introduce two additional decision dimensions: the expert budget of each layer and the identities of the active experts. In contrast, RIVET constructs sparse draft paths at both the routed-FFN and expert levels in MoE models.

\subsection{Speculative Inference for MoE Models}

Existing studies of speculative inference for MoE models mainly focus on performance modeling and memory-constrained deployment. MoESD analyzes how model sparsity and batch size jointly affect speculative-verification efficiency, and identifies an acceleration regime for MoE models at moderate batch sizes that differs from that of dense models \citep{huang2025moesd}. On the system side, SpecMoE uses expert hotness and a periodic expert-replacement policy to reduce CPU--GPU expert migration in offloaded MoE inference \citep{bang2026specmoe}. SS-MoE combines expert-subset self-drafting with caching, prefetching, and a
confidence policy to support on-device deployment under limited GPU memory \citep{zheng2026ssmoe}. Overall, these studies improve MoE speculative decoding mainly through expert migration and cache management. In contrast, RIVET focuses on constructing a sparse draft path within the same MoE model and dynamically reduces expert computation during drafting while retaining complete target-model verification.

\begin{figure*}[t]
  \centering
  \includegraphics[width=\textwidth]{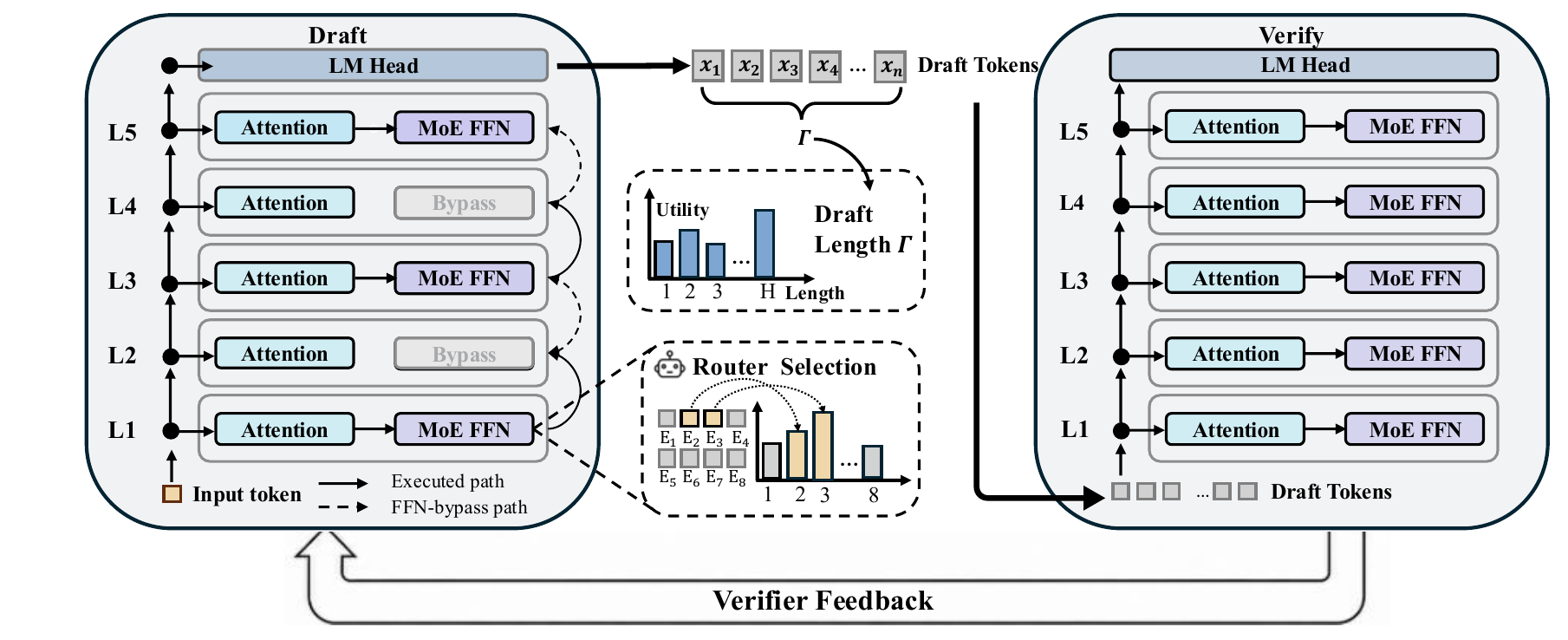}
  \caption{Overview of RIVET.
  The sparse draft path (left) uses historical verifier feedback to bypass low-impact FFNs and current router information to allocate and select active experts within the retained FFNs. The adaptive draft length $\Gamma^{(r)}$ controls the number of candidate tokens generated in each speculative round. The unchanged target path (right) verifies the candidate block using the standard speculative acceptance rule, and the completed verification outcomes guide subsequent draft decisions.}
  \label{fig:rivet_overview}
\end{figure*}

\section{RIVET}
\label{sec:method}

RIVET reuses the same MoE model for drafting and verification, without an auxiliary drafter or additional training. It constructs a sparse draft path by reducing FFN computation, while the unchanged full model serves as the target verifier. In each speculative round, the sparse path proposes a block of candidate tokens, which the full target verifies in one forward pass using the standard speculative acceptance rule. Thus, only the draft path is sparsified.

As illustrated in Figure~\ref{fig:rivet_overview}, RIVET constructs the sparse draft path through a three-level decision mechanism. First, historical verifier feedback identifies low-impact FFN layers for bypassing in subsequent rounds. Second, statistics of the Router distribution assign an expert budget to each retained layer. Third, the native Router scores select the active experts, while the resulting draft cost and historical acceptance behavior jointly determine the speculative length.

\subsection{Verifier-Guided Online FFN Selection}
\label{sec:verifier_layer_selection}

The full target already evaluates every routed FFN while verifying a draft block. RIVET reuses this mandatory computation to estimate the importance of each FFN, without introducing an additional target pass. Let $r$ index speculative rounds, $\ell\in\{1,\ldots,L\}$ index routed FFN layers, and $t$ index token positions inside a verified block. All statistics are maintained per request and recursively aggregate evidence from completed rounds.

\paragraph{Layer contribution history.}
For layer $\ell$, we measure its relative contribution in round $r$ by
\begin{equation}
e_\ell^{(r)}
=\frac{1}{|\mathcal{V}_r|}
\sum_{t\in\mathcal{V}_r}
\frac{\left\|\mathbf{f}^{T}_{\ell,t}\right\|_2}
{\left\|\mathbf{u}^{T}_{\ell,t}\right\|_2+
 \left\|\mathbf{f}^{T}_{\ell,t}\right\|_2+\varepsilon}.
\label{eq:online_layer_contribution}
\end{equation}
Here, $\mathcal{V}_r$ denotes the valid verification prefix in round $r$: it contains the candidate positions examined up to the first rejection, or the entire candidate block when all proposals are accepted. Its cardinality $|\mathcal{V}_r|$ normalizes the score across prefixes of different lengths. $\mathbf{u}^{T}_{\ell,t}$ is the target residual stream entering routed FFN $\ell$ at position $t$; $\mathbf{f}^{T}_{\ell,t}
=F^T_\ell(\mathbf{u}^{T}_{\ell,t})$ is the output of that FFN under the target's original full-Top-$K_T$ computation; $\|\cdot\|_2$ is the Euclidean norm; and $\varepsilon>0$ prevents division by zero. A small $e_\ell^{(r)}$ means that the full target FFN makes only a small update relative to its residual input in the current round. This scale-normalized score is used only to rank FFNs for bypassing; the verifier-derived reliability separately controls how many FFNs may be skipped. Positions after the first rejection are excluded because they will not be committed.

A single round may be atypical. After the first completed round, RIVET
initializes $\mu_{\ell,1}=e_\ell^{(1)}$. For each subsequent round $r\ge2$,
it updates
\begin{equation}
\mu_{\ell,r}
=\beta_s\mu_{\ell,r-1}+(1-\beta_s)e_\ell^{(r)},\;0\le\beta_s<1.
\label{eq:layer_contribution_ema}
\end{equation}
Here, $\beta_s$ controls how quickly old observations are forgotten. A small
$\mu_{\ell,r}$ means that layer $\ell$ has made consistently small updates over
recent completed rounds. Because the full target continues to execute every
FFN during verification, this statistic remains observable even when that FFN
was bypassed by the sparse draft path.

\paragraph{Reliability-aware layer selection.}
The historical contribution estimates determine \emph{which} FFNs are
relatively unimportant, but not how many may be bypassed safely. We measure
the effective yield of round
$r$ as
\begin{equation}
y_r=\frac{a_r+1}{\Gamma^{(r)}+1}.
\label{eq:block_yield}
\end{equation}
Here, $\Gamma^{(r)}$ is the number of proposed tokens, $a_r$ is the accepted
prefix length, and the additional one accounts for the target-supplied token
committed at the end of verification. RIVET exponentially smooths the yields
of completed rounds and applies a small variation penalty, producing a
conservative reliability score $b_r$. This state is maintained independently
for every request in batched decoding.

We compute the reliability score from the smoothed verification yield
$\bar{y}_r$ and its deviation $d_r$:
\begin{equation}
\begin{aligned}
\bar{y}_1 &= y_1, \qquad d_1=0,\\
\bar{y}_r
&=\beta_y\bar{y}_{r-1}+(1-\beta_y)y_r,\\
d_r
&=\beta_d d_{r-1}
 +(1-\beta_d)\left|y_r-\bar{y}_{r-1}\right|,\\
b_r
&=\bar{y}_r-\lambda_d d_r,
\end{aligned}
\qquad r\ge2.
\label{eq:verifier_reliability}
\end{equation}
Here, $0\le\beta_y,\beta_d<1$ are smoothing factors, and
$\lambda_d\ge0$ controls the penalty for unstable verification yields.
Thus, $b_r$ is high only when recent verification yields are both high
and stable.

Let $\mathcal{B}(Z_r,b_r)$ be a bounded hysteresis controller for the
FFN-bypass budget. Based on the reliability state $b_r$, it increases,
decreases, or retains the current budget $Z_r$, where
$Z_r=|\mathcal{Z}_r|$ is the number of FFNs bypassed in round $r$.
Let $\mathcal{P}$ denote a protected set containing the first few and the
final routed FFNs. The next-round bypass set is
\begin{equation}
\mathcal{Z}_{r+1}
=\operatorname{Bottom}_{\mathcal{B}(Z_r,b_r),\,\ell\notin\mathcal{P}}
\left(\mu_{\ell,r}\right).
\label{eq:online_bypass_selection}
\end{equation}
The operator $\operatorname{Bottom}$ returns the unprotected layers with the
smallest historical contributions. Layers in $\mathcal{Z}_{r+1}$ bypass only
the routed FFN; their attention and residual paths remain active. Thus,
verifier contributions determine which FFNs to bypass, while historical
acceptance determines how many to bypass.

\subsection{Router-Informed Expert Allocation}
\label{sec:router_allocation}

For every retained FFN, RIVET uses the native Router distribution of the current draft token to decide both the number and identities of active
experts. The decision is token-specific: two tokens passing through the same layer may receive different expert budgets. Because the Router scores are available before expert execution, this decision is made for the current token and does not require a second routing operation.

\paragraph{Cumulative Router mass.}
In speculative round $r$, let
$p^{(r)}_{\ell,t,(1)}\ge\cdots\ge p^{(r)}_{\ell,t,(K_T)}$ denote the sorted,
normalized native Top-$K_T$ Router weights for draft token $t$ at routed FFN
$\ell$. We define the cumulative Router mass $M^{(r)}_{\ell,t}(k)$ retained by
the first $k$ experts as
\begin{equation}
M^{(r)}_{\ell,t}(k)
=\sum_{i=1}^{k}p^{(r)}_{\ell,t,(i)},
\qquad k\in\{1,\ldots,K_T\}.
\label{eq:cumulative_mass}
\end{equation}
Here, $K_T$ is the target's native routing width and the Top-$K_T$ weights sum
to one. Thus, $1-M^{(r)}_{\ell,t}(k)$ is the Router weight omitted when the
draft executes only the first $k$ experts. This quantity is a routing-mass
surrogate rather than a direct measure of output error.

\paragraph{Router uncertainty.}
The normalized Router entropy $H^{(r)}_{\ell,t}$ describes the dispersion of
the complete Top-$K_T$ distribution:
\begin{equation}
H^{(r)}_{\ell,t}
=-\frac{1}{\log K_T}
\sum_{i=1}^{K_T}
p^{(r)}_{\ell,t,(i)}
\log p^{(r)}_{\ell,t,(i)}.
\label{eq:router_entropy}
\end{equation}
The normalized entropy lies in $[0,1]$: a low value means that a few experts
dominate, while a high value means that the Router distributes weight across
many experts. RIVET uses this entropy as a token- and layer-specific uncertainty
signal: a concentrated distribution supports a smaller expert set, whereas a
diffuse distribution calls for retaining more Router mass.

\paragraph{Entropy-corrected sufficient expert set.}
We define the retained-mass target $\tau^{(r)}_{\ell,t}$ for the current token
and layer as
\begin{equation}
\tau^{(r)}_{\ell,t}
=\operatorname{clip}\left(
\tau_0+\delta(2H^{(r)}_{\ell,t}-1),
\tau_{\min},\tau_{\max}
\right).
\label{eq:adaptive_mass_target}
\end{equation}
Here,
$\operatorname{clip}(x,a,b)=\min\{\max\{x,a\},b\}$ restricts $x$ to
the interval $[a,b]$. The parameter $\tau_0$ is a fixed retained-mass
operating point, $\delta\ge0$ controls the uncertainty-driven adjustment,
and $0<\tau_{\min}\le\tau_0\le\tau_{\max}\le1$ are the global bounds.
A high-entropy distribution increases the target and therefore retains more
experts, whereas a low-entropy distribution decreases it.

We then define the current expert budget $K^{(r)}_{\ell,t}$ as the smallest
support whose cumulative Router mass reaches this target,
\begin{equation}
K^{(r)}_{\ell,t}
=\min\left\{
k\in\{1,\ldots,K_T\}:
M^{(r)}_{\ell,t}(k)\ge\tau^{(r)}_{\ell,t}
\right\}.
\label{eq:expert_budget}
\end{equation}
The selected budget always lies in $\{1,\ldots,K_T\}$ and adapts to the
current Router distribution under a single rule. RIVET executes the first $K^{(r)}_{\ell,t}$ experts under the native
Router ranking and preserves their original gating weights without
renormalization. It therefore introduces no expert predictor and no learned
parameters: distribution shape determines how many experts are executed, and
native ranking determines their identities.

\subsection{Request-Adaptive Draft Length}
\label{sec:dynamic_gamma}

The optimal draft length varies with request difficulty, recent acceptance, and the amount of expert computation retained by the sparse draft path. RIVET therefore chooses $\Gamma$ independently for each request instead of using a global fixed length. Before online evidence becomes available, the first round is initialized from the concentration of the request's prefill distribution: more confident requests start with a longer block, whereas uncertain requests start conservatively.

For each feasible candidate length $g\in\mathcal{G}_r$, RIVET assigns a utility
score
\begin{equation}
U_r(g)=\frac{\widehat A_r(g)}{1+g\eta_r}.
\label{eq:gamma_utility}
\end{equation}
Here, $\widehat A_r(g)$ is estimated from request-local, exponentially
decayed position-wise acceptance statistics; unobserved positions retain
their prior estimates, allowing untried candidate lengths to be scored.
The quantity $\eta_r$ is the latest normalized cost of one sparse draft token. The denominator accounts for
one target verification and the cost of generating $g$ draft tokens. RIVET then
selects
\begin{equation}
\Gamma^{(r+1)}
=\underset{g\in\mathcal{G}_r}{\arg\max}\;U_r(g).
\label{eq:gamma_objective}
\end{equation}
The feasible set $\mathcal{G}_r$ contains the integer lengths supported by the
remaining request horizon. Thus, RIVET favors a longer block only when its expected progress
outweighs its additional draft cost.

Two causal safeguards prevent overreaction. After a rejection, the desired
length is capped at one position beyond the accepted prefix; between adjacent
rounds, the deployed length may change by at most $\Delta_{\max}$. Full
acceptance therefore permits gradual growth, whereas rejection contracts the
block toward the first unsupported position without treating the unobserved
suffix as failed evidence.

Exact controller thresholds, initialization rules, and frozen settings are
provided in the supplementary material.

\subsection{Overall Decoding Procedure}
\label{sec:rivet_algorithm}

Algorithm~\ref{alg:rivet} summarizes how verifier-guided layer selection,
Router-Informed expert allocation, and adaptive draft length are integrated
into the complete RIVET decoding procedure.

\begin{algorithm}[h]
\caption{RIVET decoding for one request}
\label{alg:rivet}
\begin{algorithmic}[1]
\REQUIRE Target model $P$ and prompt $x$
\STATE Prefill $P$ and initialize the first-round draft length from prompt
confidence
\STATE Initialize $Z_0=0$, $\mathcal{Z}_0=\varnothing$, the online verifier
states, and the expected-yield state
\WHILE{the request is unfinished}
    \FOR{$i=1$ to $\Gamma^{(r)}$}
        \FOR{routed layer $\ell=1$ to $L$}
            \IF{$\ell\in\mathcal{Z}_r$}
                \STATE Bypass the routed FFN and retain attention/residual paths
            \ELSE
                \STATE Compute native Router scores
                \STATE Select $K^{(r)}_{\ell,i}$ using cumulative Router mass
                and uncertainty; execute the first $K^{(r)}_{\ell,i}$ experts
            \ENDIF
        \ENDFOR
        \STATE Append one autoregressive draft token
    \ENDFOR
    \STATE Run one unchanged full-$K_T$ target verification pass and collect
    the per-layer scalars in Eq.~\eqref{eq:online_layer_contribution}
    \STATE Commit the accepted prefix and correction/bonus token
    \STATE Crop and commit request-local KV state at its own frontier
    \STATE Update the verifier history, $Z_{r+1}$, and
    $\mathcal{Z}_{r+1}$ from the completed round
    \STATE Update the expected-yield state and choose
    $\Gamma^{(r+1)}$ using Eq.~\eqref{eq:gamma_objective}
\ENDWHILE
\RETURN Generated sequence
\end{algorithmic}
\end{algorithm}

\section{Experiments}
\label{sec:experiments}

\input{Tables/main_results}

\subsection{Experimental Setup}
\label{sec:experimental-setup}

\paragraph{Models and tasks.}
We evaluate RIVET on the public DeepSeek-MoE-16B and Qwen3-30B-A3B checkpoints without additional training~\citep{dai2024deepseekmoe}.
Spec-Bench~\citep{xia2024specbench} provides six task categories: MT-Bench, translation, summarization, question answering, mathematical reasoning, and retrieval-augmented generation.
Each category contains 80 prompts, and methods sharing a backbone use identical prompts and decoding settings.

\paragraph{Metrics and protocol.}
We report end-to-end wall-clock speedup over vanilla autoregressive decoding (AR) on the same backbone and candidate-token acceptance rate $\alpha$. Speedup is the ratio of aggregate AR latency to aggregate method latency, while $\alpha$ is the fraction of drafted candidate tokens accepted by the target model. Timing includes drafting, target verification, acceptance and correction, and controller overhead. We average three runs per prompt and obtain 95\% confidence intervals from 10,000 paired prompt-level bootstrap resamples.

\paragraph{Baselines.}
We compare RIVET against AR and three training-free self-speculative decoding methods: Draft \& Verify~\citep{zhang2024draftverify}, SWIFT~\citep{xia2025swift}, and KnapSpec~\citep{cha2026knapspec}. Their original layer- or module-level draft policies are adapted to the same MoE backbones while retaining standard target verification. We additionally evaluate fixed sparse-draft configurations with $\Gamma=4$: Top-4/Top-6 on Qwen3-30B-A3B (native Top-8) and Top-2/Top-4 on DeepSeek-MoE-16B (native Top-6), with shared experts unchanged.

\paragraph{System.}
Experiments were conducted on a single NVIDIA RTX PRO 6000 Blackwell Server Edition GPU (96\,GB) with PyTorch 2.8.0, CUDA 12.8,
Transformers 4.57.6, and vLLM 0.11.0
~\citep{paszke2019pytorch,wolf2020transformers}. All controller hyperparameters are fixed before evaluation; their values
and selection protocol are provided in the supplementary material.

\subsection{Main Results on MoE Backbones}
\label{sec:main-results}

Table~\ref{tab:main-results} compares RIVET with three adapted dense-model
baselines and two fixed sparse-draft configurations on two MoE backbones.
RIVET reaches $1.35$--$1.55\times$ task-level speedup on DeepSeek-MoE-16B
and $1.28$--$1.49\times$ on Qwen3-30B-A3B, with macro-averages of $1.44\times$ and $1.40\times$
(95\% CIs: $[1.432,1.448]$ and $[1.396,1.405]$), respectively. In contrast, the adapted dense-model baselines have
macro-average speedups between $0.38\times$ and $0.80\times$ and therefore
fail to accelerate either MoE backbone.

The fixed configurations confirm that reducing draft-side expert computation
can accelerate decoding, but also expose a trade-off: smaller expert budgets
reduce drafting cost at the expense of candidate acceptance, whereas larger
budgets retain draft quality but require more computation. RIVET achieves the
highest macro-average speedup on both backbones by dynamically balancing expert
allocation and draft length rather than applying a single fixed configuration.

\subsection{Scaling with Batch Size}
\label{sec:batch-scaling}

\begin{figure}[!t]
  \centering
  \includegraphics[width=\columnwidth]{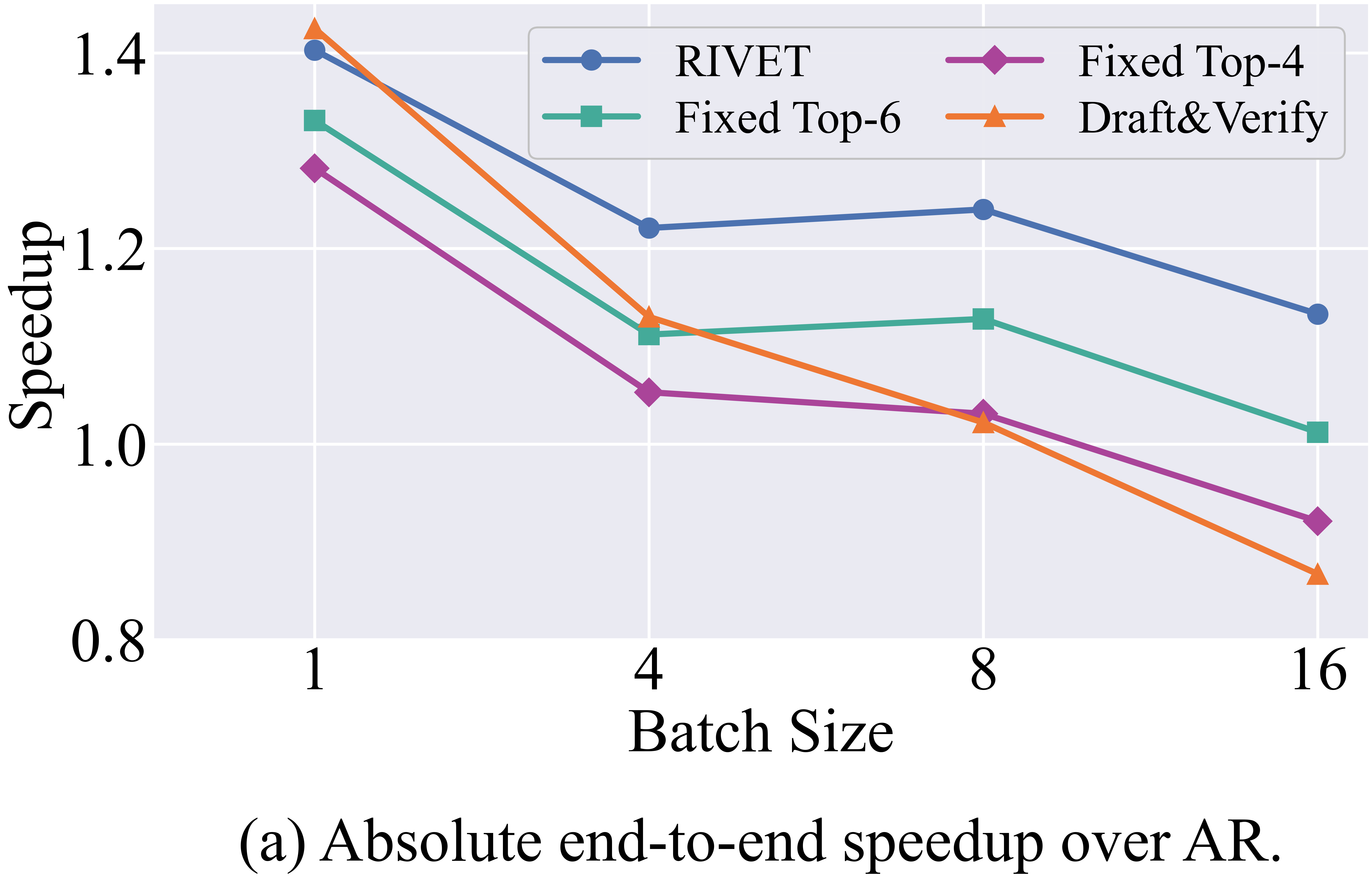}
  \par
  \includegraphics[width=\columnwidth]{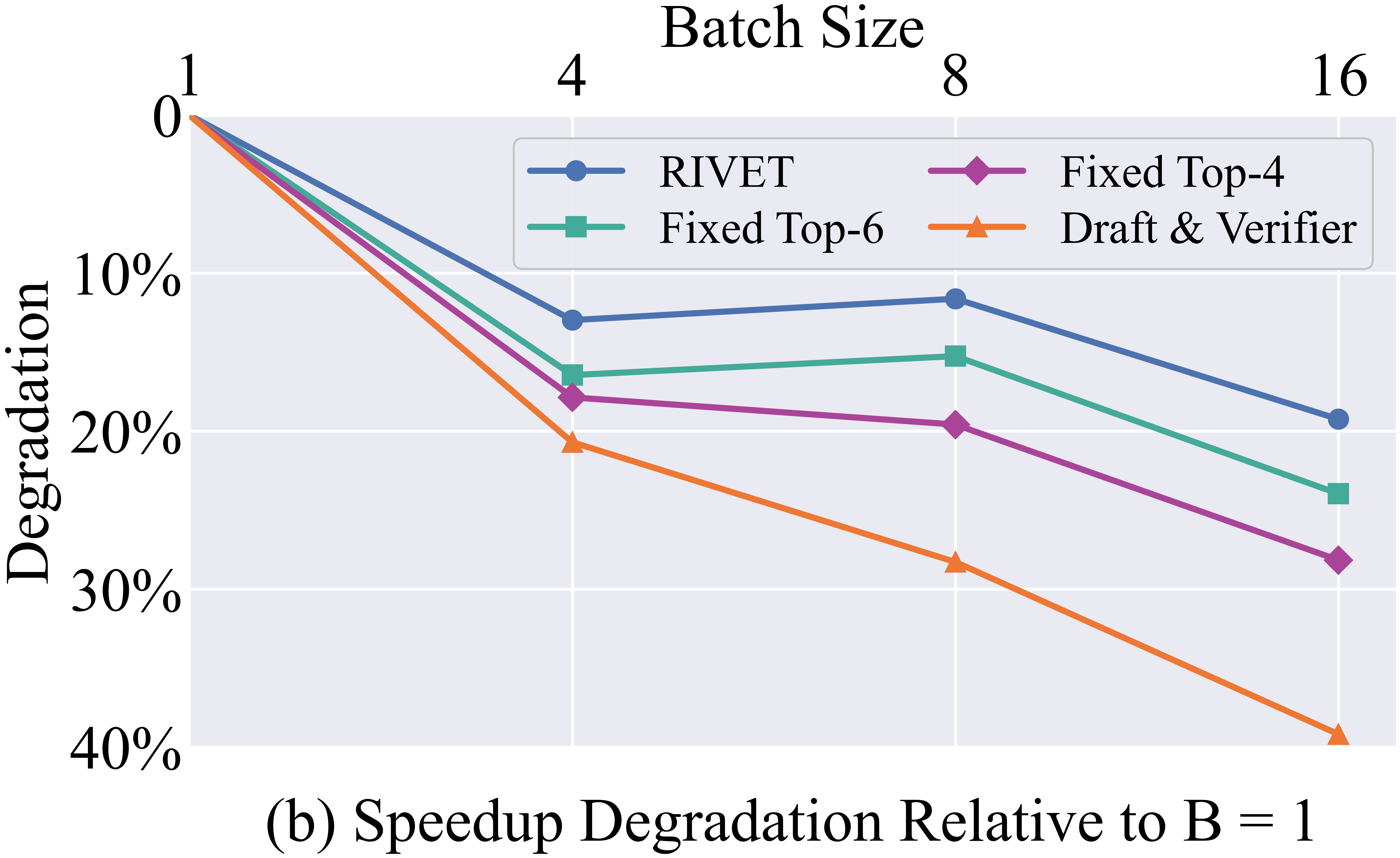}
  \caption{Batch-size scaling of RIVET and the baselines. RIVET and Fixed
Top-4/Top-6 use the same MoE backbone, while Draft \& Verify is shown as the
strongest dense-model reference. All speedups are measured against the
corresponding AR baseline, and the degradation in (b) is normalized to each
method's own $B=1$ speedup; lower is better.}
  \label{fig:batchsize}
\end{figure}

Figure~\ref{fig:batchsize} reports (a) absolute end-to-end speedup over AR and (b) Batch-1-normalized speedup degradation. RIVET and Fixed Top-4/Top-6 are evaluated on the same MoE backbone and runtime. Draft \& Verify is shown as
the representative dense-model baseline because it achieves the highest
speedup among Draft \& Verify, KnapSpec, and SWIFT at every tested batch size;
the complete results for the other two methods are provided in the
supplementary material.

As shown in Figure~\ref{fig:batchsize}(a), RIVET achieves the highest absolute
speedup at every tested batch size and remains faster than AR throughout the
entire range. At $B=16$, Fixed Top-4 and Draft \& Verify have fallen below the
$1\times$ break-even point, whereas RIVET continues to provide positive
acceleration. However, absolute speedup alone does not distinguish batch-size robustness from a stronger batch-one
starting point.

We therefore define the Batch-1-normalized speedup degradation as \(D(B)=1-S(B)/S(1)\), where \(S(B)\) is the speedup at batch size \(B\); we report \(D(B)\) as a percentage, with lower values indicating better retention. As shown in Figure~\ref{fig:batchsize}(b), RIVET exhibits
the lowest degradation at every non-unit batch size. At $B=16$, it loses only
$19.24\%$ of its batch-one speedup, compared with $23.96$--$28.16\%$ for the
fixed configurations and $39.18\%$ for Draft \& Verify. 

The comparison with Draft \& Verify reflects both the MoE--dense architectural
difference and the decoding policy, whereas the same-backbone comparison with
Fixed Top-4/Top-6 controls for the architectural factor. RIVET's lower
degradation relative to both fixed configurations therefore shows that its
batch-size robustness does not arise from the MoE architecture alone; the
adaptive sparse-draft policy provides an additional benefit. We next examine this explanation through a latency breakdown of routed FFNs at larger batch sizes.

\subsection{Latency Breakdown}
\label{sec:latency-breakdown}

\begin{figure}[!ht]
  \centering
  \includegraphics[width=\columnwidth]{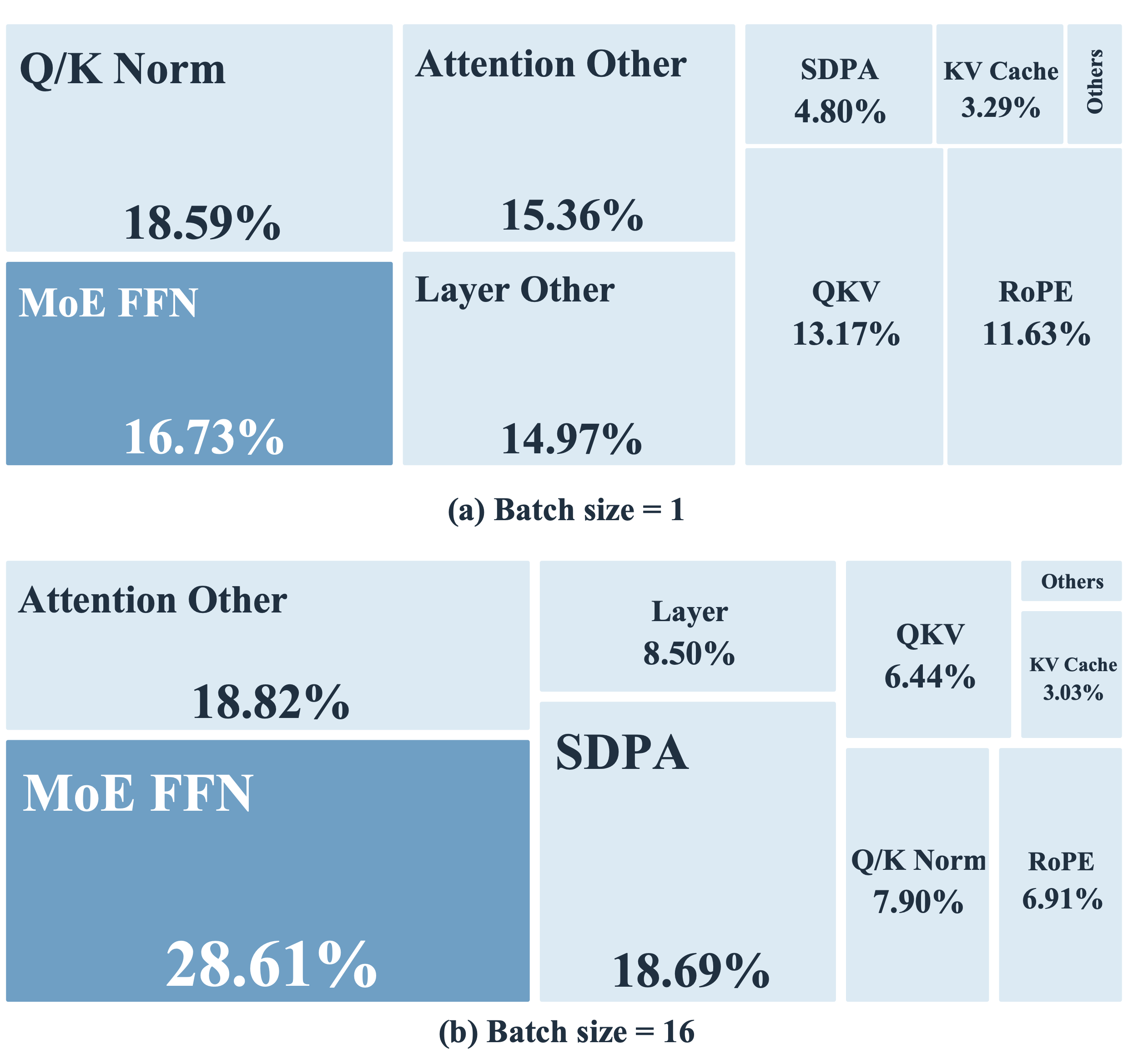}
  \caption{Normalized composition of draft-generation latency at
  (a) batch size $B=1$ and (b) batch size $B=16$.
  Each rectangle's area is proportional to the corresponding component's
  latency share, which is also shown numerically.}
  \label{fig:latency-breakdown}
\end{figure}

Figure~\ref{fig:latency-breakdown} compares normalized draft-latency composition at batch sizes 1 and 16. Because the values are normalized within each batch size, the comparison characterizes a shift in latency composition rather than absolute latency growth.

The MoE FFN share increases from 16.73\% at batch size $B=1$ to 28.61\% at $B=16$.
It consequently becomes the largest individual latency component at the larger batch size.

Meanwhile, the SDPA share increases from 4.80\% to 18.69\%, indicating that attention-related operations also remain substantial.
Thus, MoE FFN is not the sole bottleneck, but its relative importance grows with batch size.
RIVET directly targets this expanding component through layer and expert adaptation.This shift provides a systems-level explanation for the batch-size results in Figure~\ref{fig:batchsize}: the computation reduced by RIVET accounts for an increasing fraction of the draft path at larger batches.

\subsection{Ablation Study}
\label{sec:ablation}

Table~\ref{tab:ablation} presents an incremental ablation on Qwen3-30B-A3B at batch size one. All variants use identical tasks, prompts, and generation settings. Starting from vanilla autoregressive decoding, we progressively introduce expert tailoring, verifier feedback,
and adaptive draft length.

Expert tailoring alone increases the speedup from $1.0000\times$ to
$1.3540\times$, accounting for most of RIVET's acceleration by reducing
draft-side expert computation. Adding verifier feedback further improves
the speedup to $1.3712\times$ by using completed verification rounds to
refine subsequent draft paths. Finally, adaptive draft length raises the
speedup to $1.4016\times$ by adjusting the candidate-block length according
to recent acceptance behavior.

The results reveal a clear division of roles among the three components.
Expert tailoring contributes $0.3540$ of RIVET's total $0.4016$ increase in
the speedup factor over AR, making Router-Informed expert selection the
primary source of average acceleration. Verifier feedback provides a smaller
but positive gain because it acts selectively, adjusting subsequent draft
paths only when completed verification rounds identify low-impact FFNs.
Adaptive draft length provides the remaining improvement by matching the
candidate-block length to recent acceptance behavior. Thus, expert tailoring
supplies the dominant reduction in draft cost, while verifier feedback and
adaptive draft length improve RIVET's adaptation across different contexts
and speculative states. The three components are complementary, with each addressing a distinct aspect of draft efficiency and jointly contributing to RIVET's overall acceleration. Because the ablation is cumulative, the monotonic improvement across rows A--D shows that every added component provides a positive marginal end-to-end benefit over the preceding configuration.

\begin{table}[h]
  \centering
  \setlength{\tabcolsep}{5pt}

  \begin{tabular}{@{}c p{0.58\columnwidth} c@{}}
    \toprule
    Variant & Description & Speedup \\
    \midrule
    A & Autoregressive decoding (AR)
      & $1.0000\times$ \\
    B & + Expert Tailoring
      & $1.3540\times$ \\
    C & + Verifier Feedback
      & $1.3712\times$ \\
    D &+ Adaptive Draft Length (RIVET)
      & $1.4016\times$ \\
    \bottomrule
  \end{tabular}

  \caption{Incremental ablation on Qwen3-30B-A3B at batch size one.
  Each row adds the indicated component to the preceding configuration.}
  \label{tab:ablation}
\end{table}

\section{Conclusion}

This work presented RIVET, a training-free self-speculative decoding framework that adapts sparse draft computation to the conditional structure of mixture-of-experts language models. Instead of transferring coarse layer-skipping policies from dense Transformers, RIVET constructs each draft
path through a hierarchical decision process. The target path remains unchanged and applies the standard speculative acceptance rule, preserving the decoding semantics of the original model without auxiliary training or a separate drafter.

Our end-to-end evaluation across MoE models, generation tasks, and batch sizes shows that expert-level draft adaptation can translate MoE sparsity into practical wall-clock acceleration: all twelve model--task combinations outperform AR, with speedup reaching $1.55\times$. The lower batch-normalized degradation relative to both fixed sparse-draft configurations and the strongest dense-model reference further indicates that this robustness does not arise from the MoE architecture alone. The results also demonstrate that acceptance rate alone is insufficient to characterize speculative decoding: the allocation of routed-expert computation, the cost of the draft path, and the efficiency of block verification must be considered jointly. 

\bibliography{aaai2027}


\end{document}

%% file: Tables/main_results.tex
\begin{table*}[t]
  \centering
  \begingroup
  \small
  \setlength{\tabcolsep}{1mm}
  \begin{tabular}{@{}l *{7}{c c}@{}}
    \toprule
    & \multicolumn{6}{c}{\textbf{Generation Tasks}}
    & \multicolumn{6}{c}{\textbf{Reasoning and Retrieval Tasks}}
    & \multicolumn{2}{c}{} \\
    \cmidrule(lr){2-7}\cmidrule(lr){8-13}
    Method
    & \multicolumn{2}{c}{MT-Bench}
    & \multicolumn{2}{c}{Trans.}
    & \multicolumn{2}{c}{Summ.}
    & \multicolumn{2}{c}{QA}
    & \multicolumn{2}{c}{Math}
    & \multicolumn{2}{c}{RAG}
    & \multicolumn{2}{c}{Macro Avg.} \\
    \cmidrule(lr){2-3}\cmidrule(lr){4-5}\cmidrule(lr){6-7}
    \cmidrule(lr){8-9}\cmidrule(lr){10-11}\cmidrule(lr){12-13}
    \cmidrule(l){14-15}
    & Spd. & $\alpha$ & Spd. & $\alpha$ & Spd. & $\alpha$
    & Spd. & $\alpha$ & Spd. & $\alpha$ & Spd. & $\alpha$
    & Spd. & $\alpha$ \\
    \midrule

    \multicolumn{15}{c}{DeepSeek-MoE-16B} \\
    Draft \& Verify
    & $0.71\times$ & 31.5\% & $0.62\times$ & 15.3\%
    & $0.71\times$ & 42.5\% & $0.69\times$ & 31.3\%
    & $0.73\times$ & 35.7\% & $0.69\times$ & 34.3\%
    & $0.69\times$ & 31.8\% \\
    SWIFT
    & $0.36\times$ & 74.5\% & $0.35\times$ & 62.5\%
    & $0.39\times$ & 76.4\% & $0.37\times$ & 70.6\%
    & $0.44\times$ & 73.1\% & $0.37\times$ & 77.4\%
    & $0.38\times$ & 72.4\% \\
    KnapSpec
    & $0.75\times$ & 79.0\% & $0.74\times$ & 75.3\%
    & $0.78\times$ & 80.5\% & $0.76\times$ & 80.8\%
    & $0.81\times$ & 88.2\% & $0.77\times$ & 79.4\%
    & $0.77\times$ & 80.5\% \\
    Fixed Top-2
    & $1.28\times$ & 75.7\% & $1.30\times$ & 78.2\%
    & $1.30\times$ & 77.5\% & $1.17\times$ & 67.6\%
    & $1.35\times$ & 82.3\% & $1.29\times$ & 76.7\%
    & $1.28\times$ & 76.3\% \\    
    Fixed Top-4
    & $1.39\times$ & 83.2\% & $1.38\times$ & 82.7\%
    & $1.40\times$ & 83.3\% & $1.32\times$ & 77.8\%
    & $1.43\times$ & 86.5\% & $1.38\times$ & 82.5\%
    & $1.38\times$ & 82.7\% \\
    \textbf{RIVET}
    & $\mathbf{1.45\times}$ & 80.5\% & $\mathbf{1.46\times}$ & 81.6\%
    & $\mathbf{1.45\times}$ & 81.4\% & $\mathbf{1.35\times}$ & 75.4\%
    & $\mathbf{1.55\times}$ & 85.3\% & $\mathbf{1.39\times}$ & 77.4\%
    & $\mathbf{1.44\times}$ & 80.2\% \\

    \midrule

    \multicolumn{15}{c}{Qwen3-30B-A3B} \\
    Draft \& Verify
    & $0.59\times$ & 43.7\% & $0.70\times$ & 58.2\%
    & $0.78\times$ & 55.4\% & $0.67\times$ & 43.6\%
    & $0.67\times$ & 48.8\% & $0.80\times$ & 63.7\%
    & $0.70\times$ & 52.2\% \\
    SWIFT
    & $0.47\times$ & 75.8\% & $0.50\times$ & 70.1\%
    & $0.46\times$ & 88.4\% & $0.45\times$ & 79.0\%
    & $0.50\times$ & 70.9\% & $0.45\times$ & 84.5\%
    & $0.47\times$ & 78.1\% \\
    KnapSpec
    & $0.78\times$ & 79.1\% & $0.79\times$ & 84.6\%
    & $0.82\times$ & 85.3\% & $0.78\times$ & 84.1\%
    & $0.80\times$ & 87.7\% & $0.81\times$ & 86.1\%
    & $0.80\times$ & 84.5\% \\
    Fixed Top-4
    & $1.28\times$ & 85.5\% & $1.35\times$ & 89.8\%
    & $1.24\times$ & 81.8\% & $1.20\times$ & 78.0\%
    & $1.35\times$ & 91.1\% & $1.27\times$ & 84.7\%
    & $1.28\times$ & 85.2\% \\    
    Fixed Top-6
    & $1.32\times$ & 87.9\% & $1.37\times$ & 90.8\%
    & $1.33\times$ & 89.0\% & $1.30\times$ & 85.8\%
    & $1.37\times$ & 91.6\% & $1.30\times$ & 87.3\%
    & $1.33\times$ & 88.7\% \\
    \textbf{RIVET}
    & $\mathbf{1.40\times}$ & 85.7\% & $\mathbf{1.49\times}$ & 90.0\%
    & $\mathbf{1.39\times}$ & 84.1\% & $\mathbf{1.28\times}$ & 78.1\%
    & $\mathbf{1.46\times}$ & 90.3\% & $\mathbf{1.37\times}$ & 84.9\%
    & $\mathbf{1.40\times}$ & 85.5\% \\

    \bottomrule
  \end{tabular}
  \endgroup
  \caption{End-to-end performance on two MoE backbones at batch size one.
We report wall-clock speedup (Spd.) over each backbone's vanilla
autoregressive decoding and average candidate acceptance rate $\alpha$.
The fixed-budget baselines use Top-4/Top-6 routed experts for
Qwen3-30B-A3B (native Top-8) and Top-2/Top-4 for DeepSeek-MoE-16B
(native Top-6).
}
  \label{tab:main-results}
\end{table*}

%% file: main.bbl
\begin{thebibliography}{17}
\providecommand{\natexlab}[1]{#1}

\bibitem[{Bang et~al.(2026)Bang, Cho, Hwang, Chung, and Rhu}]{bang2026specmoe}
Bang, J.; Cho, E.; Hwang, R.; Chung, J.; and Rhu, M. 2026.
\newblock {SpecMoE}: A Fast and Efficient Mixture-of-Experts Inference via
  Self-Assisted Speculative Decoding.
\newblock In \emph{Proceedings of the 63rd ACM/IEEE Design Automation
  Conference (DAC)}.
\newblock Also available as arXiv:2604.10152.

\bibitem[{Cha et~al.(2026)Cha, Kim, Han, Yang, and Han}]{cha2026knapspec}
Cha, S.; Kim, G.; Han, D.; Yang, T.; and Han, I. 2026.
\newblock {KnapSpec}: Self-Speculative Decoding via Adaptive Layer Selection as
  a Knapsack Problem.
\newblock In \emph{Proceedings of the 43rd International Conference on Machine
  Learning}.
\newblock Also available as arXiv:2602.20217.

\bibitem[{Chen et~al.(2023)Chen, Borgeaud, Irving, Lespiau, Sifre, and
  Jumper}]{chen2023accelerating}
Chen, C.; Borgeaud, S.; Irving, G.; Lespiau, J.-B.; Sifre, L.; and Jumper, J.
  2023.
\newblock Accelerating Large Language Model Decoding with Speculative Sampling.
\newblock \emph{arXiv preprint arXiv:2302.01318}.

\bibitem[{Dai et~al.(2024)Dai, Deng, Zhao, Xu, Gao, Chen, Li, Zeng, Yu, Wu,
  Xie, Li, Huang, Luo, Ruan, Sui, and Liang}]{dai2024deepseekmoe}
Dai, D.; Deng, C.; Zhao, C.; Xu, R.~X.; Gao, H.; Chen, D.; Li, J.; Zeng, W.;
  Yu, X.; Wu, Y.; Xie, Z.; Li, Y.~K.; Huang, P.; Luo, F.; Ruan, C.; Sui, Z.;
  and Liang, W. 2024.
\newblock {DeepSeekMoE}: Towards Ultimate Expert Specialization in
  Mixture-of-Experts Language Models.
\newblock In \emph{Proceedings of the 62nd Annual Meeting of the Association
  for Computational Linguistics (Volume 1: Long Papers)}, 1280--1297. Bangkok,
  Thailand: Association for Computational Linguistics.

\bibitem[{{DeepSeek-AI}(2026)}]{deepseekai2026deepseekv4}
{DeepSeek-AI}. 2026.
\newblock {DeepSeek-V4}: Towards Highly Efficient Million-Token Context
  Intelligence.
\newblock \emph{arXiv preprint arXiv:2606.19348}.

\bibitem[{Elhoushi et~al.(2024)Elhoushi, Shrivastava, Liskovich, Hosmer, Wasti,
  Lai, Mahmoud, Acun, Agarwal, Roman, Aly, Chen, and
  Wu}]{elhoushi2024layerskip}
Elhoushi, M.; Shrivastava, A.; Liskovich, D.; Hosmer, B.; Wasti, B.; Lai, L.;
  Mahmoud, A.; Acun, B.; Agarwal, S.; Roman, A.; Aly, A.; Chen, B.; and Wu,
  C.-J. 2024.
\newblock {LayerSkip}: Enabling Early Exit Inference and Self-Speculative
  Decoding.
\newblock In \emph{Proceedings of the 62nd Annual Meeting of the Association
  for Computational Linguistics (Volume 1: Long Papers)}, 12622--12642.
  Bangkok, Thailand: Association for Computational Linguistics.

\bibitem[{Fedus, Zoph, and Shazeer(2022)}]{fedus2022switch}
Fedus, W.; Zoph, B.; and Shazeer, N. 2022.
\newblock Switch Transformers: Scaling to Trillion Parameter Models with Simple
  and Efficient Sparsity.
\newblock \emph{Journal of Machine Learning Research}, 23(120): 1--39.

\bibitem[{Huang et~al.(2025)Huang, Zhu, Zhan, Hu, Mao, Yu, Liu, and
  Zhang}]{huang2025moesd}
Huang, Z.; Zhu, L.; Zhan, Z.; Hu, T.; Mao, W.; Yu, X.; Liu, Y.; and Zhang, T.
  2025.
\newblock {MoESD}: Unveil Speculative Decoding's Potential for Accelerating
  Sparse {MoE}.
\newblock In \emph{Advances in Neural Information Processing Systems},
  volume~38.

\bibitem[{Leviathan, Kalman, and Matias(2023)}]{leviathan2023fast}
Leviathan, Y.; Kalman, M.; and Matias, Y. 2023.
\newblock Fast Inference from Transformers via Speculative Decoding.
\newblock In \emph{Proceedings of the 40th International Conference on Machine
  Learning}, volume 202 of \emph{Proceedings of Machine Learning Research},
  19274--19286. PMLR.

\bibitem[{{OpenAI}(2025)}]{openai2025gptoss}
{OpenAI}. 2025.
\newblock gpt-oss-120b {\&} gpt-oss-20b Model Card.
\newblock \emph{arXiv preprint arXiv:2508.10925}.

\bibitem[{Paszke et~al.(2019)Paszke, Gross, Massa, Lerer, Bradbury, Chanan,
  Killeen, Lin, Gimelshein, Antiga, Desmaison, K{\"o}pf, Yang, DeVito, Raison,
  Tejani, Chilamkurthy, Steiner, Fang, Bai, and Chintala}]{paszke2019pytorch}
Paszke, A.; Gross, S.; Massa, F.; Lerer, A.; Bradbury, J.; Chanan, G.; Killeen,
  T.; Lin, Z.; Gimelshein, N.; Antiga, L.; Desmaison, A.; K{\"o}pf, A.; Yang,
  E.; DeVito, Z.; Raison, M.; Tejani, A.; Chilamkurthy, S.; Steiner, B.; Fang,
  L.; Bai, J.; and Chintala, S. 2019.
\newblock {PyTorch}: An Imperative Style, High-Performance Deep Learning
  Library.
\newblock In \emph{Advances in Neural Information Processing Systems},
  volume~32, 8024--8035.

\bibitem[{Su, Giannoula, and Pekhimenko(2023)}]{su2023synergy}
Su, Q.; Giannoula, C.; and Pekhimenko, G. 2023.
\newblock The Synergy of Speculative Decoding and Batching in Serving Large
  Language Models.
\newblock \emph{arXiv preprint arXiv:2310.18813}.

\bibitem[{Wolf et~al.(2020)Wolf, Debut, Sanh, Chaumond, Delangue, Moi, Cistac,
  Rault, Louf, Funtowicz, Davison, Shleifer, von Platen, Ma, Jernite, Plu, Xu,
  Le~Scao, Gugger, Drame, Lhoest, and Rush}]{wolf2020transformers}
Wolf, T.; Debut, L.; Sanh, V.; Chaumond, J.; Delangue, C.; Moi, A.; Cistac, P.;
  Rault, T.; Louf, R.; Funtowicz, M.; Davison, J.; Shleifer, S.; von Platen,
  P.; Ma, C.; Jernite, Y.; Plu, J.; Xu, C.; Le~Scao, T.; Gugger, S.; Drame, M.;
  Lhoest, Q.; and Rush, A.~M. 2020.
\newblock Transformers: State-of-the-Art Natural Language Processing.
\newblock In \emph{Proceedings of the 2020 Conference on Empirical Methods in
  Natural Language Processing: System Demonstrations}, 38--45. Online:
  Association for Computational Linguistics.

\bibitem[{Xia et~al.(2025)Xia, Li, Zhang, Du, and Li}]{xia2025swift}
Xia, H.; Li, Y.; Zhang, J.; Du, C.; and Li, W. 2025.
\newblock {SWIFT}: On-the-Fly Self-Speculative Decoding for {LLM} Inference
  Acceleration.
\newblock In \emph{The Thirteenth International Conference on Learning
  Representations}.

\bibitem[{Xia et~al.(2024)Xia, Yang, Dong, Wang, Li, Ge, Liu, Li, and
  Sui}]{xia2024specbench}
Xia, H.; Yang, Z.; Dong, Q.; Wang, P.; Li, Y.; Ge, T.; Liu, T.; Li, W.; and
  Sui, Z. 2024.
\newblock Unlocking Efficiency in Large Language Model Inference: A
  Comprehensive Survey of Speculative Decoding.
\newblock In \emph{Findings of the Association for Computational Linguistics:
  ACL 2024}, 7655--7671. Bangkok, Thailand: Association for Computational
  Linguistics.

\bibitem[{Zhang et~al.(2024)Zhang, Wang, Li, Shou, Chen, Chen, and
  Mehrotra}]{zhang2024draftverify}
Zhang, J.; Wang, J.; Li, H.; Shou, L.; Chen, K.; Chen, G.; and Mehrotra, S.
  2024.
\newblock Draft {\&} Verify: Lossless Large Language Model Acceleration via
  Self-Speculative Decoding.
\newblock In \emph{Proceedings of the 62nd Annual Meeting of the Association
  for Computational Linguistics (Volume 1: Long Papers)}, 11263--11282.
  Bangkok, Thailand: Association for Computational Linguistics.

\bibitem[{Zheng, Xu, and Wang(2026)}]{zheng2026ssmoe}
Zheng, P.; Xu, W.; and Wang, H. 2026.
\newblock Self-Speculative Decoding for On-device {MoE} Acceleration.
\newblock In \emph{Proceedings of the ACM Web Conference 2026 (WWW)},
  5155--5164.

\end{thebibliography}
